\documentclass[11pt]{article}

\usepackage[final]{acl}

\usepackage{times}
\usepackage{latexsym}
\usepackage[T1]{fontenc}
\usepackage[utf8]{inputenc}
\usepackage{microtype}

\usepackage{graphicx}
\usepackage{booktabs}
\usepackage{multirow}
\usepackage{amsmath}
\usepackage{amssymb}
\usepackage{array}
\usepackage{xcolor}
\usepackage{subcaption}
\usepackage{colortbl}
\usepackage{algorithm}
\usepackage{algpseudocode}
\usepackage{tikz}
\usetikzlibrary{arrows.meta,positioning,fit,backgrounds,calc,shapes.geometric}

\newcommand{\egal}{\textsc{EGAL}}
\newcommand{\qnov}{$Q_{\text{nov}}$}
\newcommand{\qfeas}{$Q_{\text{feas}}$}

\newcommand{\best}[1]{\textbf{#1}}
\newcommand{\projecturl}{https://alvi-uiu.github.io/EGAL/}
\newcommand{\githuburl}{https://github.com/alvi-uiu/EGAL}
\newcommand{\hfurl}{https://huggingface.co/datasets/alvi77/EGAL-Benchmark-1000}

\newcommand{\hicon}[2][1.05em]{\raisebox{-0.18em}{\includegraphics[height=#1]{#2}}}
\newcommand{\uiu}{\hicon[0.95em]{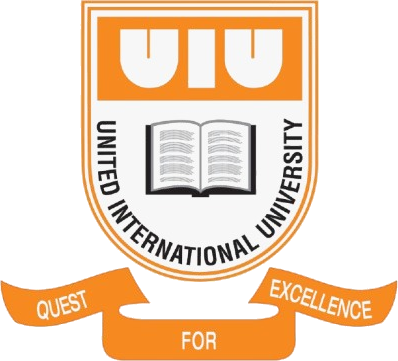}}
\newcommand{\brac}{\hicon[0.95em]{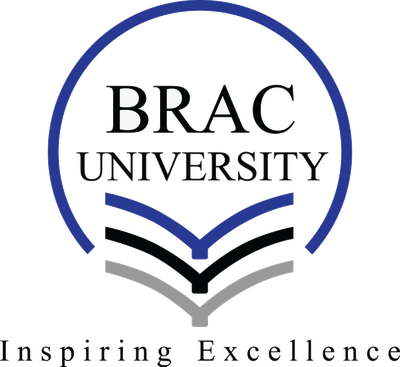}}
\newcommand{\mailuser}[1]{\href{mailto:#1@bscse.uiu.ac.bd}{{\fontfamily{zi4}\selectfont #1}}}

\newenvironment{promptbox}[1][1em]
  {\par\addvspace{3pt}%
   \begin{list}{}{%
     \setlength{\leftmargin}{#1}%
     \setlength{\rightmargin}{0pt}%
     \setlength{\labelwidth}{0pt}%
     \setlength{\labelsep}{0pt}%
     \setlength{\itemindent}{0pt}%
     \setlength{\listparindent}{0pt}%
     \setlength{\topsep}{0pt}%
     \setlength{\partopsep}{0pt}%
     \setlength{\parsep}{3pt}%
     \setlength{\itemsep}{0pt}}%
   \item[]\footnotesize\raggedright\sloppy}
  {\end{list}\addvspace{3pt}\par}

\title{\raisebox{-0.42em}{\includegraphics[height=1.85em]{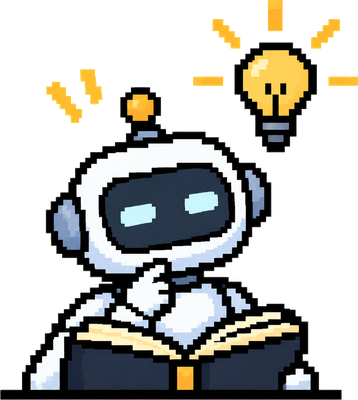}}\,%
       \egal{}: Evidence-Grounded Multi-Agent Adversarial Learning\\
       at Inference Time for Research Ideation}

\author{%
  Riasad Alvi\,\uiu$^{\dagger}$,
  Md. Ahashan Habib\,\uiu,
  Md. Faiyaz Abdullah Sayeedi\,\uiu\brac \\[3pt]
  \normalfont\uiu\,United International University, Bangladesh,
  \brac\,BRAC University, Bangladesh \\[2pt]
  \normalfont\small\{\mailuser{ralvi212069}, \mailuser{mhabib201261},
  \mailuser{msayeedi212049}\}@bscse.uiu.ac.bd \\[5pt]
  \normalfont\small
  \hicon[0.95em]{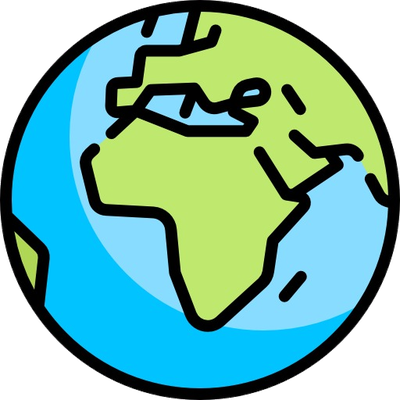}\,\href{\projecturl}{Project Page} \qquad
  \hicon[0.95em]{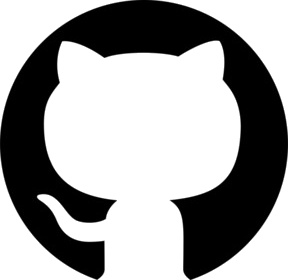}\,\href{\githuburl}{GitHub/EGAL} \qquad
  \hicon[0.95em]{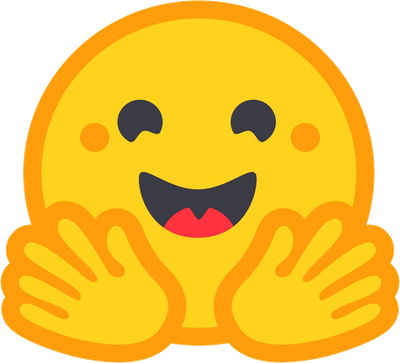}\,\href{\hfurl}{HuggingFace/Datasets/EGAL-Benchmark-1000}
}

\hypersetup{pdftitle={EGAL: Evidence-Grounded Multi-Agent Adversarial Learning at Inference Time for Research Ideation},
  pdfauthor={Riasad Alvi, Md. Ahashan Habib, Md. Faiyaz Abdullah Sayeedi}}
\begin{document}
\maketitle
{\renewcommand{\thefootnote}{\fnsymbol{footnote}}%
 \footnotetext[2]{Corresponding author.}}

\begin{abstract}
Large language models have shown promise in automating research ideation,
yet their quality is fundamentally constrained by the frozen parametric knowledge
encoded during pre-training.
We introduce \egal{} (\textbf{E}vidence-\textbf{G}rounded \textbf{A}dversarial
\textbf{L}earning), an inference-time multi-agent framework that addresses this
limitation by grounding every adversarial optimisation step in dynamically retrieved
external evidence.
An \emph{Optimizer} agent converts identified weaknesses into targeted literature
queries within the same inference call, injecting retrieved contrasting papers
into each subsequent revision step.
A \emph{Dual-Criterion Discriminator} enforces convergence only when the revised idea
both improves over the previous iteration and demonstrably addresses the retrieved
evidence, preventing surface-quality plateaus from masking unresolved evidence gaps.
Across 1{,}000 papers spanning five scientific domains and nine open-weight language
models (7B--685B parameters), \egal{} improves feasibility by 22--31\% over a
parametric adversarial baseline.
Over the same baseline, the Evidence Engagement Rate rises from 21\% to 68\% and
the share of ideas free of direct contradiction by the retrieved evidence from
71\% to 91\%, indicating that the refined ideas explicitly engage the retrieved
literature rather than only improving surface fluency.
\end{abstract}

\section{Introduction}
\label{sec:intro}

Generating research ideas that are both novel and technically feasible is
among the most demanding tasks in scientific inquiry.
Large language models (LLMs) have recently shown genuine promise in this area:
systems ranging from graph-grounded ideation to fully automated research pipelines
produce ideas competitive with those of trained human
researchers~\citep{wang2023scimon,baek2024researchagent,lu2024aiscientist,li2024chainofideas,si2024can},
and generation quality consistently grows with the depth of literature engagement.

A parallel line of work refines LLM outputs at inference time without any
parameter update.
Self-Refine~\citep{madaan2024self} shows that iterative self-feedback loops
substantially improve diverse generation tasks, and subsequent work formalises
this as inference-time optimisation via textual
gradients~\citep{yang2024opro,yuksekgonul2024textgrad}, where natural-language
critiques steer revisions toward better outputs.
Multi-agent debate~\citep{du2023improving,liang2023encouraging} extends the idea
further: an adversarial Optimizer yields stronger revisions than the Generator's
own self-evaluation.

The critical limitation of purely parametric adversarial loops is that textual
gradients derive entirely from frozen pre-training knowledge: the Optimizer cannot
consult post-cutoff literature, may hallucinate citations, or mischaracterise an
active sub-field.
This problem is especially acute for feasibility, which depends on recent
experimental results, available datasets, and validated protocols: precisely
the knowledge most likely to be outdated or absent in a parametric model.

We introduce \egal{} (\textbf{E}vidence-\textbf{G}rounded \textbf{A}dversarial
\textbf{L}earning), an inference-time multi-agent framework that addresses this
limitation by grounding every adversarial optimisation step in dynamically
retrieved external evidence.
\egal{} makes two targeted contributions: \emph{Criticism-Steered Adaptive
Retrieval} (CSAR), which converts the Optimizer's weakness analysis into targeted
literature queries within the same inference call (no extra LLM call); and a
\emph{Dual-Criterion Discriminator}, which terminates the loop only when both
quality improvement and evidence engagement are satisfied.

We evaluate \egal{} on 1{,}000 papers across five domains and nine open-weight
models (7B--685B parameters): feasibility improves by 22--31\% over a parametric
adversarial baseline; Evidence Engagement Rate (EER) rises from 21\% to 68\% and
Freedom from Contradiction (FC) from 71\% to 91\%, indicating explicit engagement
with the retrieved literature rather than surface fluency alone.
Notably, a 7B-class model with \egal{} surpasses the feasibility of a 72B-class
model without retrieval, showing that evidence grounding can substantially offset
parameter-count disadvantages.

Our contributions are as follows:
\begin{itemize}
  \item \emph{CSAR}: converts the Optimizer's
        weakness analysis into targeted literature queries within the same inference
        call, keeping the evidence set aligned with the idea's evolving deficiencies
        (\S\ref{subsec:csar}).
  \item \emph{Dual-Criterion Discriminator}: a convergence gate requiring both
        conventional quality improvement and demonstrable engagement with every
        retrieved contrasting paper before terminating the adversarial loop
        (\S\ref{subsec:discriminator}).
  \item \emph{EGAL-Benchmark-1000}: a curated 1{,}000-paper benchmark spanning five
        scientific domains, with systematic evaluation across nine open-weight model
        families revealing how retrieval benefit scales with model capacity
        (\S\ref{sec:experiments}).
\end{itemize}

\section{Related Work}
\label{sec:related}

\paragraph{Automated Research Ideation.}
LLM-based research ideation spans knowledge-graph-grounded
systems~\citep{wang2023scimon,baek2024researchagent}, sequential chain
organisation~\citep{li2024chainofideas}, and fully automated end-to-end
pipelines~\citep{lu2024aiscientist}.
A large-scale human study confirms that LLM-generated ideas are rated novel by
expert researchers, but feasibility remains the primary
shortfall~\citep{si2024can,guo2024ideabench,hu2024nova}.
\egal{} targets precisely this feasibility gap by issuing weakness-targeted
retrieval queries at every iteration, keeping the evidence set aligned with
the idea's evolving deficiencies rather than a fixed initial topic.

\paragraph{Inference-Time Optimisation and Multi-Agent Systems.}
Self-Refine~\citep{madaan2024self} establishes that iterative self-feedback
improves generation quality without parameter updates; subsequent work formalises
this via textual gradients~\citep{yang2024opro,yuksekgonul2024textgrad}, where
natural-language critiques steer revisions toward better outputs.
Adversarial multi-agent debate~\citep{du2023improving,liang2023encouraging}
extends this further: an external Optimizer yields stronger revisions than
self-evaluation alone, and the Generator--Optimizer--Discriminator structure
underlying \egal{} follows this design.
\egal{} addresses their shared parametric limitation: CSAR grounds each textual
gradient in dynamically retrieved contrasting papers, and the Dual-Criterion
Discriminator enforces convergence only when both quality improvement and evidence
engagement are satisfied, a principled notion of optimality absent from prior designs.

\paragraph{Retrieval-Augmented Generation.}
Iterative retrieval approaches such as SELF-RAG~\citep{asai2023selfrag} and
CRITIC~\citep{gou2023critic} demonstrate that evidence-grounding at multiple
generation steps substantially reduces hallucination; neither, however, applies
criticism-steering within an adversarial ideation loop.
Prior scientific ideation systems derive retrieval queries from the input context,
which remains fixed throughout
generation~\citep{wang2023scimon,baek2024researchagent}.
\egal{}'s CSAR instead derives queries from the Optimizer's current weakness
analysis: as the idea evolves and different gaps emerge, queries adapt accordingly,
targeting the specific deficiency each preceding revision left unresolved.

\section{Methodology}
\label{sec:method}

\begin{figure*}[t]
  \centering
  \includegraphics[width=\textwidth]{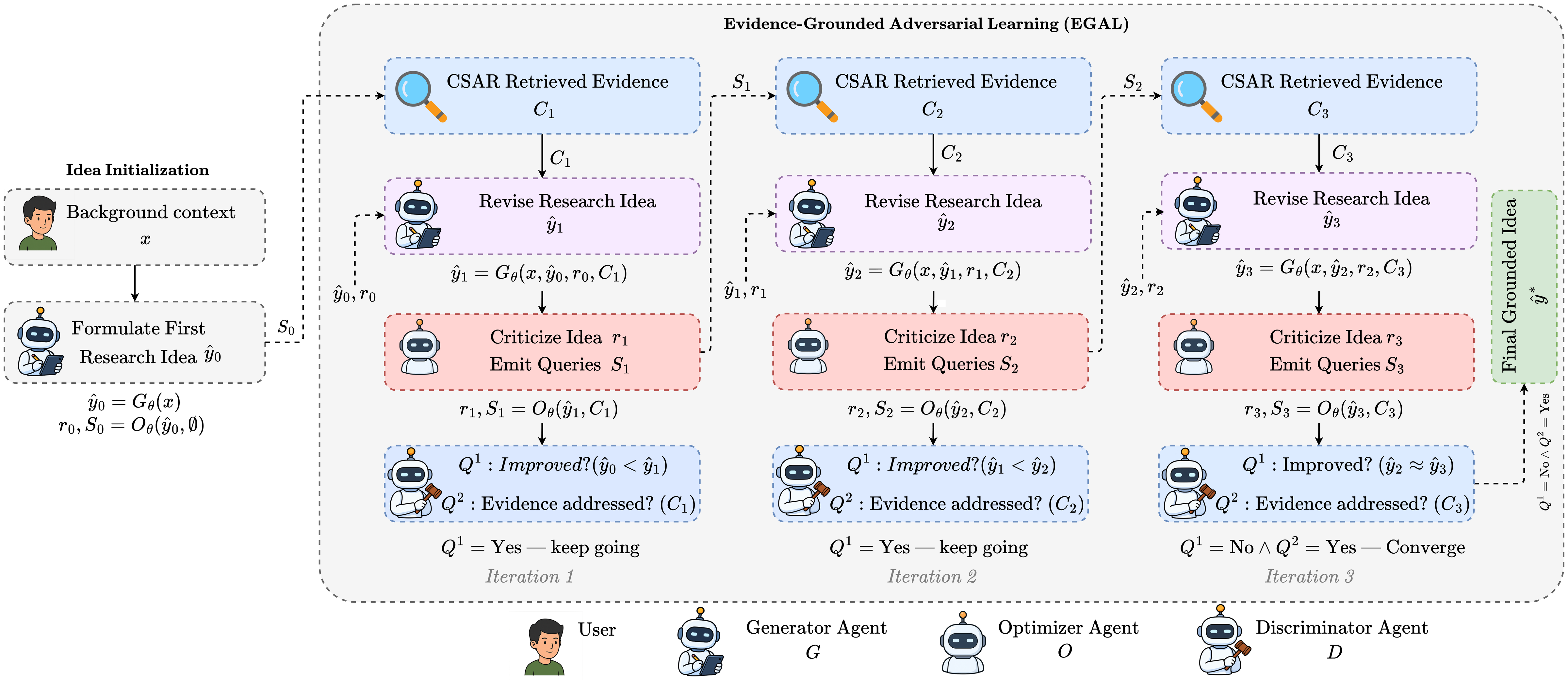}
  \caption{%
    The \egal{} pipeline.
    The Optimizer $O$ critiques each idea and emits weakness-based queries
    $\mathcal{S}_{i-1}$ in the same call; CSAR turns them into the evidence set
    $\mathcal{C}_i$ ($\mathcal{C}_1$ comes from the queries $\mathcal{S}_0$ on the
    initial idea $\hat{y}_0$). The Generator $G$ revises $\hat{y}_{i-1}$ using the
    critique $r_{i-1}$ and $\mathcal{C}_i$.
    The Dual-Criterion Discriminator $D$ stops the loop only when there is no further
    quality improvement ($Q^1{=}$No) and the evidence is addressed ($Q^2{=}$Yes);
    otherwise the next iteration begins.
  }
  \label{fig:pipeline}
\end{figure*}

Figure~\ref{fig:pipeline} illustrates the \egal{} pipeline.

\subsection{Problem Formulation}
\label{subsec:formulation}

Let $x = \{b_1, \ldots, b_k\}$ be a \emph{background context} consisting of
$k$ reference paper abstracts associated with a target paper $t$.
The task is to generate a structured research idea $\hat{y}$ specifying
title, problem statement, objective, hypothesis, method, and expected impact,
which would plausibly constitute a contribution in the same research space as $t$
and be evaluated as superior to $t$ on a quality dimension
$\delta \in \{\mathrm{novelty},\, \mathrm{feasibility}\}$.
We cast this as an iterative optimisation problem:
\begin{equation}
  \hat{y}^{*} = \arg\max_{\hat{y}}\; Q(\hat{y},\, t,\, \delta),
  \label{eq:objective}
\end{equation}
where $Q$ is the relative quality ranking metric defined in~\S\ref{subsec:metric}
and improvement is driven by \emph{textual gradients}, natural-language
critiques from an Optimizer agent that steer the Generator towards higher-quality
revisions.

The fundamental limitation of \emph{parametric} adversarial systems is that
the critique $r_i$ that an Optimizer agent $O$ (\S\ref{subsec:agents}) produces
for the idea $\hat{y}_i$ at iteration $i$ derives entirely from the LLM's frozen
knowledge $\theta$: $r_i = O_\theta(\hat{y}_i)$.
\egal{} addresses this by conditioning each Optimizer call on dynamically
retrieved external evidence $\mathcal{C}_i$:
\begin{equation}
  r_i,\; \mathcal{S}_i \;=\; O_\theta\!\left(\hat{y}_i,\; \mathcal{C}_i\right),
  \label{eq:grounded-gradient}
\end{equation}
where $r_i$ is the natural-language critique and $\mathcal{S}_i$ is a set of
targeted search queries emitted simultaneously in the same inference call.
The \emph{evidence set} $\mathcal{C}_i$ is built by the CSAR procedure
(\S\ref{subsec:csar}) from the queries $\mathcal{S}_{i-1}$ of the previous
critique: it contains the retrieved papers that pass a topical-relevance threshold
and a contrast criterion, ranked by similarity and truncated to two or three
papers ($\mathcal{C}_i{=}\emptyset$ if fewer than two pass).
Since $\mathcal{C}_0{=}\emptyset$, the first evidence set $\mathcal{C}_1$ is
retrieved with the queries $\mathcal{S}_0$ that $O$ emits when critiquing the
initial idea $\hat{y}_0$.

\subsection{Multi-Agent System}
\label{subsec:agents}

\egal{} instantiates three LLM-powered agents, each implemented as a prompted
inference call to a base model $\theta$.
Every agent receives a \emph{meta-prompt} specifying the target research domain
and quality dimension $\delta$.

\paragraph{Generator $G$.}
$G$ produces a structured research idea from the background context, the prior
idea, the prior critique, and the current evidence set:
\begin{equation}
  \hat{y}_i \;=\; G_\theta\!\left(x,\; \hat{y}_{i-1},\; r_{i-1},\; \mathcal{C}_i\right).
  \label{eq:generator}
\end{equation}
The generation prompt explicitly instructs $G$ to (i)~address every weakness
identified in $r_{i-1}$ and (ii)~differentiate the revised idea from each paper
in $\mathcal{C}_i$ by explicitly stating how it departs from or builds upon each
retrieved finding.
At initialisation ($i{=}0$), $\hat{y}_0 = G_\theta(x)$ with
$r_{-1} = \emptyset$ and $\mathcal{C}_0 = \emptyset$.

\paragraph{Optimizer $O$.}
$O$ critiques the current idea against both $\delta$ and the evidence
$\mathcal{C}_i$, jointly emitting critique $r_i$ and search queries $\mathcal{S}_i$
(Eq.~\ref{eq:grounded-gradient}).
A structured output format
(\texttt{CRITIQUE:}~$r_i$;\
\texttt{WEAKNESS\_$j$:}~$w_j$\ \texttt{|\ QUERY\_$j$:}~$s_j$
for $j \!\in\! \{1,2,3\}$)
allows deterministic parsing of $\mathcal{S}_i = \{s_1, s_2, s_3\}$ without
an additional inference call.

\paragraph{Discriminator $D$.}
$D$ issues two binary verdicts per iteration and enforces the convergence
criterion described in~\S\ref{subsec:discriminator}.
To remove the discriminator as a confounding variable when comparing generators,
$D$ is fixed to Qwen2.5-72B-Instruct across all experimental conditions.

\subsection{Criticism-Steered Adaptive Retrieval}
\label{subsec:csar}

The key insight behind CSAR is that the Optimizer's critique already encodes
\emph{precisely which gap in the current literature} the idea fails to address;
those gaps can be converted into retrieval queries without an additional LLM
inference call.
CSAR executes three steps at the start of each iteration $i \geq 1$:

\paragraph{Step~1: Candidate retrieval.}
For each query $s \in \mathcal{S}_{i-1}$, we issue a request to the Semantic
Scholar Graph API~\citep{kinney2023semantic} requesting the \texttt{title},
\texttt{tldr}, \texttt{abstract}, and \texttt{year} fields for the top-5
results.
The raw candidate pool is:
\begin{equation}
  \widetilde{\mathcal{P}}_i \;=\;
  \bigcup_{s \in \mathcal{S}_{i-1}} \mathrm{SemanticScholar}(s,\, 5).
  \label{eq:retrieval}
\end{equation}

\paragraph{Step~2: Contrast filtering.}
A paper $p \in \widetilde{\mathcal{P}}_i$ is retained if and only if it satisfies
two criteria simultaneously.
\textit{Topical relevance}: the cosine similarity between BGE-small-en-v1.5
sentence embeddings~\citep{xiao2023cpack} (English variant of the C-Pack family)
of $p$'s abstract and the current idea
$\hat{y}_{i-1}$ exceeds a threshold $\tau{=}0.45$.
\textit{Contrast signal}: the abstract contains at least one of the
diagnostic phrases \textit{however}, \textit{contrary to},
\textit{fails to}, \textit{unlike prior}, which are lexical markers of
position-taking or result-qualification in scientific writing.
Surviving papers are ranked by cosine similarity; the top 2--3 form the evidence
set $\mathcal{C}_i$.
Because this filtering step operates on locally cached embeddings, it adds no
API cost.

\paragraph{Step~3: Evidence injection.}
Each paper in $\mathcal{C}_i$ is serialised as a structured triple
(title; key finding; contrasting claim) and prepended to both the Generator
prompt (Eq.~\ref{eq:generator}) and the Optimizer prompt
(Eq.~\ref{eq:grounded-gradient}) for iteration $i$.
The Generator's prompt instructs it to state explicitly how each retrieved paper
is addressed in the revision, making evidence engagement directly measurable
post-hoc (\S\ref{subsec:evidence}).

At $i{=}1$, search queries $\mathcal{S}_0$ derive from the Optimizer's critique
of the initial idea $\hat{y}_0$; retrieval anchored to an already-revised idea's
remaining gaps therefore begins at $i{\geq}2$.
Algorithm~\ref{alg:csar} (Appendix~\ref{app:algorithms}) formalises the complete procedure.
When the candidate pool yields fewer than two papers passing both filters,
CSAR returns $\emptyset$ and the iteration degrades gracefully to
parametric-only refinement.

\subsection{Dual-Criterion Discriminator}
\label{subsec:discriminator}

A single improvement-based convergence criterion is insufficient when textual
gradients are grounded in retrieved evidence: an idea may plateau on conventional
quality metrics while still failing to engage with directly contrasting published
work, leaving verifiable gaps unaddressed.
We define a \emph{Dual-Criterion Discriminator} that issues two independent binary
verdicts at each iteration $i$:
\begin{align}
  Q^1_i &\;=\; D_{Q1}\!\left(\hat{y}_{i-1},\; \hat{y}_i,\; r_{i-1}\right)
           \;\in\; \{\textsc{Yes},\;\textsc{No}\}, \label{eq:q1} \\[2pt]
  Q^2_i &\;=\; D_{Q2}\!\left(\hat{y}_i,\; \mathcal{C}_i\right)
           \;\in\; \{\textsc{Yes},\;\textsc{No}\}. \label{eq:q2}
\end{align}
$Q^1_i$ (\textit{quality improvement}) asks whether $\hat{y}_i$ represents a
significant improvement over $\hat{y}_{i-1}$ on dimension $\delta$, given the
critique $r_{i-1}$ that prompted the revision.
$Q^2_i$ (\textit{evidence grounding}) asks whether $\hat{y}_i$ meaningfully
addresses every paper in $\mathcal{C}_i$, that is, whether the revision
explicitly differentiates from or incorporates each retrieved contrasting work.

\paragraph{Convergence criterion.}
The loop terminates at iteration $i$ if and only if:
\begin{equation}
  Q^1_i = \textsc{No} \;\wedge\; Q^2_i = \textsc{Yes}.
  \label{eq:convergence}
\end{equation}
Condition~\eqref{eq:convergence} encodes a precise notion of optimality: the
idea has stopped improving in conventional quality ($Q^1_i {=} \textsc{No}$)
\emph{and} is demonstrably grounded in the retrieved evidence
($Q^2_i {=} \textsc{Yes}$).
If $Q^1_i {=} \textsc{No}$ but $Q^2_i {=} \textsc{No}$, iteration continues:
the idea has plateaued in surface quality but has not yet engaged with the
contrasting evidence, so further revision is warranted.
If $Q^1_i {=} \textsc{Yes}$, iteration continues regardless of $Q^2_i$.
When $\mathcal{C}_i = \emptyset$ owing to a CSAR coverage gap, $Q^2_i$ is set
to \textsc{Yes} by convention (there are no retrieved papers left unengaged),
reducing the criterion to $Q^1_i {=} \textsc{No}$, equivalent to a
single-criterion discriminator for that iteration.
A hard budget of $T{=}10$ iterations prevents non-termination.
The complete procedure is formalised in Algorithm~\ref{alg:egal}
(Appendix~\ref{app:algorithms}); the total LLM cost per paper is
$4i_{\text{stop}} + 2$ calls (one $G$, one $O$, and two $D$ calls per iteration,
plus one initialisation call each), as CSAR emits queries within the $O$ call and
adds no extra inference steps; the fixed 72B discriminator accounts for 25--69\% of
this cost, depending on the generator size.

\subsection{Evaluation Metric}
\label{subsec:metric}

We assess generated idea quality using \emph{Relative Quality Ranking} $Q$,
which measures how generated ideas compare against the target paper's own
contribution without relying on absolute quality scores:
\begin{equation}
  Q \;=\; \frac{n_t - 1}{n},
  \label{eq:Q}
\end{equation}
where $n_t \in \{1, \ldots, n{+}1\}$ is the rank of the target paper's idea
among $n{+}1$ candidates ($n$ generated ideas plus the target itself),
ordered from highest to lowest quality by an LLM judge on dimension $\delta$.
Rank $n_t {=} 1$ means the target paper is judged best; rank $n_t {=} n{+}1$
means all $n$ generated ideas surpass the target.
Accordingly, $Q \in \bigl\{0,\;\tfrac{1}{n},\;\ldots,\;\tfrac{n-1}{n},\;1\bigr\}$,
with higher values indicating stronger generated ideas.
With $n{=}3$, as in all experiments, $Q \in \{0,\;0.33,\;0.67,\;1.0\}$.
The discrete support constrains single-paper resolution; averaging over papers
yields a finer-grained score, but differences below ${\approx}0.03$ (fewer than
one paper in ten changing rank) should be interpreted with care.

The target paper's idea is anonymised and inserted at a random position in the
ranking prompt to prevent the judge from exploiting position bias.
We evaluate two independent dimensions, reporting \qnov{} (novelty)
and \qfeas{} (feasibility) as separate metrics throughout all experiments.
$Q$ is averaged across all papers in the evaluation set for each condition.

\section{Experimental Setup}
\label{sec:experiments}


\paragraph{Dataset.}
We evaluate on EGAL-Benchmark-1000, a curated collection of 1{,}000
high-quality scientific papers published in 2024 across five domains:
\textit{Health and Medicine} (250 papers),
\textit{Genetics and Molecular Biology} (200),
\textit{Environmental Sciences} (185),
\textit{Neuroscience and Cognitive Sciences} (180),
and \textit{Technology and Engineering} (185).
A paper qualifies if it appeared at a recognised domain-leading venue or
accumulated at least 20 citations within 12 months of publication.
Papers are excluded where feasible if they overlap with the pre-training data cutoff of the
evaluated models; exceptions required to preserve domain balance are documented in
Appendix~\ref{app:dataset}.
For each target paper $t_i$ we extract a background context $x_i$ comprising
abstracts of its cited reference papers, providing the foundational grounding
used to generate research ideas~\citep{wang2023scimon,baek2024researchagent}.
Full dataset construction details are provided in Appendix~\ref{app:dataset}.

\paragraph{Generator and Optimizer Models.}
We evaluate nine open-weight models spanning five tiers
(7B to 685B; see Table~\ref{tab:main}): Mistral-7B, Qwen2.5-7B, and
Llama~3.1~8B (7B)~\citep{jiang2023mistral,qwen2025qwen25,dubey2024llama};
Mistral~Nemo~12B (12B)~\citep{mistral2024nemo}; Llama~3.3~70B and
Qwen2.5-72B (70B)~\citep{dubey2024llama,qwen2025qwen25};
Falcon-180B (180B)~\citep{almazrouei2023falcon}; and
Mixtral~8{\texttimes}22B (141B total / 39B active) and
DeepSeek-V3 (685B total / 37B active), both Mixture of Experts (MoE)~\citep{mistral2024mixtral,deepseek2024v3}.
The same model serves as both generator and optimizer; the discriminator is
fixed to Qwen2.5-72B-Instruct across all conditions to remove it as a
confounding variable.
Full identifiers are in Appendix~\ref{app:impl}.

\paragraph{Baselines.}
We compare against four conditions:
(1)~\textit{Initial} ($\hat{y}_0$): single-shot generation from background context
with no refinement;
(2)~\textit{Self-Reflection (SR)}: the generator iteratively revises its own idea
via self-evaluation~\citep{madaan2024self}, stopping when it self-assesses no
further improvement is possible (no external convergence gate);
(3)~\textit{EGAL-Parametric}: the full three-agent adversarial loop (Generator,
Optimizer, Discriminator) \emph{without} retrieval, relying entirely on parametric
LLM knowledge for textual gradients and a single improvement-based convergence
criterion;
(4)~\textit{EGAL-Full}: our complete system, augmenting the adversarial loop with
CSAR and the dual-criterion discriminator.
Three intermediate ablation conditions (\textit{EGAL-Static}, \textit{EGAL-Adaptive},
and component-removal variants) are defined and reported only in
\S\ref{subsec:ablation}.

\paragraph{Evaluation Protocol.}
We generate $n{=}3$ research ideas per target paper per condition and evaluate
independently on \textit{novelty} and \textit{feasibility} using the relative
quality ranking metric $Q$ (\S\ref{subsec:metric}).
As $\delta$ parameterises both the generator prompt and the optimizer's critique
criterion (Eq.~\ref{eq:objective}), the full pipeline runs separately for each
dimension, producing a novelty-optimised and a feasibility-optimised idea set
per paper.
Novelty rankings weight originality and conceptual departure from prior work;
feasibility rankings weight resource accessibility, methodological simplicity,
and data availability (full criteria in Appendix~\ref{app:impl}).
Qwen2.5-72B-Instruct serves as the primary autorater, used uniformly across all
conditions to mitigate self-preference bias~\citep{wataoka2024self}.
Because Qwen2.5-72B also serves as the fixed discriminator, we cross-validate
all primary findings against an independent Llama~3.3~70B-Instruct autorater
(Appendix~\ref{app:autorater}) and human expert annotations (\S\ref{subsec:human})
to confirm that shared model identity does not drive the observed gains.
The independent autorater preserves the ranking of conditions
(EGAL-Full with Qwen2.5-72B: \qfeas{} 0.589 vs.\ 0.611 under the primary autorater)
and the direction of every ablation contrast, and human experts agree with the
autorater's ranking in 88\% (novelty) and 74\% (feasibility) of idea sets
(\S\ref{subsec:human}).
Rankings are conducted without revealing which idea originates from a human paper:
the target contribution is serialised into the same six-field template as the
generated ideas, anonymised, and placed at a random position.
Because decoding is greedy, the $n{=}3$ candidates are diversified by fixed
permutations of the background-paper order, identical across conditions;
duplicate candidates are replaced, and the judge outputs a strict ranking (no ties).
No agent sees the target paper: retrieval excludes the target, its alternate
versions and near-duplicates, and abstracts that cite its title or DOI, so the
benchmark measures historically controlled ideation.
$Q$ is averaged across all 1{,}000 target papers.

\paragraph{Implementation Details.}
All generative inference uses greedy decoding with a maximum iteration budget of
$T{=}10$; full hyperparameters follow Table~\ref{tab:hyperparams}
(Appendix~\ref{app:impl}).
The ablation study (\S\ref{subsec:ablation}) is conducted on a 250-paper stratified
subset of EGAL-Benchmark-1000.

\section{Results \& Analysis}

\subsection{Main Results}
\label{subsec:main}

Table~\ref{tab:main} reports average \qnov{} and \qfeas{} across all nine models
and four conditions. We highlight three key findings.

\begin{table*}[t]
\centering
\footnotesize
\setlength{\tabcolsep}{4pt}
\begin{tabular}{l l cccc cccc}
\toprule
 & & \multicolumn{4}{c}{\textbf{Novelty} $Q_{\text{nov}}$} & \multicolumn{4}{c}{\textbf{Feasibility} $Q_{\text{feas}}$} \\
\cmidrule(lr){3-6}\cmidrule(lr){7-10}
\textbf{Tier} & \textbf{Model} & Init. & SR & Param. & Full & Init. & SR & Param. & Full \\
\midrule
\multirow{3}{*}{7B}
  & Mistral-7B        & 0.782 & 0.924 & 0.940 & \best{0.955} & 0.138 & 0.285 & 0.409 & \best{0.531} \\
  & Qwen2.5-7B        & 0.809 & 0.937 & 0.953 & \best{0.966} & 0.152 & 0.314 & 0.438 & \best{0.574} \\
  & Llama~3.1~8B      & 0.795 & 0.929 & 0.946 & \best{0.960} & 0.144 & 0.298 & 0.423 & \best{0.552} \\
\midrule
12B
  & Mistral~Nemo~12B  & 0.813 & 0.934 & 0.951 & \best{0.963} & 0.162 & 0.325 & 0.445 & \best{0.558} \\
\midrule
\multirow{2}{*}{70B}
  & Llama~3.3~70B     & 0.828 & 0.948 & 0.962 & \best{0.975} & 0.179 & 0.351 & 0.466 & \best{0.587} \\
  & Qwen2.5-72B       & 0.843 & 0.956 & 0.969 & \best{0.978} & 0.194 & 0.368 & 0.484 & \best{0.611} \\
\midrule
180B
  & Falcon-180B       & 0.854 & 0.960 & 0.972 & \best{0.980} & 0.207 & 0.381 & 0.499 & \best{0.614} \\
\midrule
\multirow{2}{*}{MoE}
  & Mixtral~8{\texttimes}22B & 0.851 & 0.959 & 0.971 & \best{0.982} & 0.203 & 0.375 & 0.491 & \best{0.600} \\
  & DeepSeek-V3       & 0.862 & 0.964 & 0.975 & \best{0.985} & 0.221 & 0.393 & 0.512 & \best{0.643} \\
\bottomrule
\end{tabular}
\caption{%
  Main results on EGAL-Benchmark-1000 (nine models, four conditions).
  Bold: best per model. Discriminator and autorater: Qwen2.5-72B-Instruct.
  Models accessed via Together AI.
}
\label{tab:main}
\end{table*}

\paragraph{EGAL-Full substantially improves feasibility across all model families.}
EGAL-Full achieves consistent, substantial gains in feasibility over EGAL-Parametric
for every tested model, with relative improvements ranging from 22.2\%
(Mixtral~8{\texttimes}22B: $0.491{\to}0.600$) to 31.1\%
(Qwen2.5-7B: $0.438{\to}0.574$).
In contrast, novelty gains are modest (absolute $\Delta{=}0.008$--$0.015$ over
Parametric), consistent with a ceiling effect: once the adversarial loop
reaches $Q_{\text{nov}}{\approx}0.94$--$0.97$, further refinement yields
diminishing marginal returns.
The high novelty baseline at the Initial condition (0.78--0.86) reflects that
unconstrained generation produces speculative hypotheses that judges consistently
rate as novel relative to the more incremental contributions of published papers;
adversarial refinement narrows but cannot substantially transcend this
pre-existing ceiling: self-reflection and parametric refinement already capture
most of the novelty headroom, and the retrieval steps add at most 0.015.
Feasibility, in contrast, starts much lower (0.14--0.22) because it depends on
verifiable external specifics such as datasets, protocols, and recent results,
which retrieval supplies.
The core contribution of \egal{} therefore lies in the feasibility
dimension, where external evidence supplies grounding that parametric
memory alone cannot reliably provide.
For Qwen2.5-72B, the EGAL-Full gain over EGAL-Parametric is $+0.127$
(95\% bootstrap CI $[0.116, 0.138]$; rank-biserial effect size 0.38).

\paragraph{\egal{} is effective across all model families and size tiers.}
No single model family dominates, and gains are consistent across all tiers
(Table~\ref{tab:main}).
Three cross-tier observations stand out.
First, Mistral~Nemo~12B ($Q_{\text{feas}}{=}0.558$) approaches 70B-tier feasibility
despite substantially fewer parameters, suggesting that instruction-following
specialisation partially substitutes for scale in this task.
Second, MoE models show a novelty--feasibility asymmetry: Mixtral~8{\texttimes}22B
posts the second-highest novelty (0.982) but weaker feasibility (0.600), reflecting
a tendency toward wide-ranging hypothesis generation at the cost of methodological
grounding.
DeepSeek-V3 achieves the highest scores on both dimensions
($Q_{\text{nov}}{=}0.985$, $Q_{\text{feas}}{=}0.643$), confirming that retrieval
benefit scales with model capability without saturation at current scales;
potential pre-training overlap for this model is discussed in Appendix~\ref{app:dataset}.
Third, retrieval benefit scales inversely with model size: 7B-class models gain
29.8--31.1\% relative feasibility improvement over EGAL-Parametric, tapering to
22.2--26.2\% for 70B-and-above models; a smaller model with \egal{} even surpasses
a $9{\times}$-larger model without retrieval on feasibility
(Appendix~\ref{app:scale}).

\paragraph{Self-reflection provides a strong but bounded improvement.}
SR substantially outperforms Initial
($\Delta_{\text{feas}}{\approx}0.15$--$0.16$,
 $\Delta_{\text{nov}}{\approx}0.10$--$0.14$), confirming it as a competitive
iterative baseline~\citep{madaan2024self}.
However, SR consistently underperforms EGAL-Parametric
($\Delta_{\text{feas}}{\approx}0.11$--$0.13$).
This gap reflects two distinct advantages of the adversarial loop: the qualitative
signal of external critique over self-generated feedback, and the principled
external convergence gate that prevents the unchecked over-refinement to which
SR's self-assessed stopping criterion is susceptible.
Together, these establish the three-agent adversarial loop, not iteration
count alone, as the primary mechanism driving improvement.

\subsection{Ablation Study}
\label{subsec:ablation}

To isolate the contribution of each \egal{} component, we conduct a controlled
ablation using Qwen2.5-72B across a 250-paper stratified subset.
Two intermediate retrieval conditions are tested alongside the main baselines:
\textit{EGAL-Static} augments EGAL-Parametric with a fixed evidence set retrieved
once from $\hat{y}_0$ (no per-iteration query refresh); \textit{EGAL-Adaptive}
refreshes queries per iteration from the Optimizer's weakness analysis but applies
only the Q1 convergence criterion.
Table~\ref{tab:ablation} reports $Q$ scores and median iterations to convergence
for six ordered conditions (Figure~\ref{fig:ablation} in Appendix~\ref{app:ablationfig}
visualises the staircase gain across both quality dimensions).
Every consecutive step improves both dimensions, with retrieval-step novelty gains
($\Delta{\leq}0.004$) bounded by the pre-existing $Q_{\text{nov}}$ ceiling.

\begin{table}[t]
\centering
\footnotesize
\setlength{\tabcolsep}{4.5pt}
\begin{tabular}{lcccc}
\toprule
\textbf{Condition} & $Q_{\text{nov}}$ & Med.~It. & $Q_{\text{feas}}$ & Med.~It. \\
\midrule
w/o Discriminator  & 0.937 & 8$^\dagger$ & 0.384 & 8$^\dagger$ \\
w/o Optimizer (SR) & 0.947 & 7           & 0.412 & 7           \\
EGAL-Parametric    & 0.968 & 6           & 0.476 & 6           \\
EGAL-Static        & 0.971 & 6           & 0.518 & 6           \\
EGAL-Adaptive      & 0.975 & 5           & 0.559 & 5           \\
\textbf{EGAL-Full} & \best{0.978} & \best{5} & \best{0.607} & \best{4} \\
\bottomrule
\end{tabular}
\caption{%
  Ablation study (Qwen2.5-72B, 250 papers). Med.~It.: median iterations over
  converged runs (paired stopping statistics in \S\ref{subsec:ablation}).
  $^\dagger$No convergence criterion; fixed at $T{=}8$ iterations (above the
  EGAL-Parametric median of 6, providing a controlled over-refinement setting).
}
\label{tab:ablation}
\end{table}

\paragraph{The discriminator is the most critical single component.}
Removing the discriminator reduces feasibility to 0.384, a drop of
0.092 below EGAL-Parametric (--19.3\%).
Without a convergence criterion, the loop runs for all 8 fixed iterations,
over-refining and progressively degrading output coherence as the Generator
incorporates increasingly diffuse and conflicting parametric critiques from the
Optimizer without a principled stopping point.
Removing the optimizer (SR condition) also degrades both metrics but less
severely, establishing that adversarial critique provides structurally distinct
signal from self-reflection even when the discriminator remains intact.

\paragraph{Criticism-steered retrieval outperforms static retrieval.}
EGAL-Adaptive improves feasibility over EGAL-Static by $+0.041$
(0.559~vs.~0.518), isolating the value of refreshing
retrieval queries at each iteration based on the Optimizer's identified weaknesses.
Static retrieval introduces relevant context at the start but cannot adapt as
the idea evolves; criticism-steered queries continue targeting the specific gap
that remains unresolved at each step.
The novelty improvement is smaller ($+0.004$), consistent with the overall
ceiling pattern on that dimension.
A matched baseline isolates criticism steering: with the same corpus and evidence
budget but queries derived directly from the current idea (single-criterion stop),
\qfeas{} reaches 0.533, so retrieval alone accounts for $+0.057$ over
EGAL-Parametric and criticism-steered queries add a further $+0.026$.
Replacing the contrast filter with relevance-only selection at the same evidence
budget lowers EGAL-Full feasibility from 0.607 to 0.590.

\paragraph{The dual-criterion discriminator improves quality.}
EGAL-Full improves over EGAL-Adaptive by $+0.048$ feasibility
(0.607~vs.~0.559).
Under EGAL-Adaptive (single Q1 criterion), the loop can terminate when the idea
plateaus on surface quality ($Q^1{=}\textsc{No}$) while contrasting papers remain
unengaged, leaving verifiable weaknesses unaddressed; Q2 prevents such stops.
Q2 only gates termination and does not alter generation, critique, or retrieval,
so EGAL-Full never stops earlier than EGAL-Adaptive on the same trajectory and the
dual criterion does not shorten refinement.
Of the 233 paired runs that converge under both conditions, 45\% stop at the same
iteration and 55\% later under EGAL-Full; none stop earlier.
Convergence within $T$ is 96\% for EGAL-Adaptive and 93\% for EGAL-Full.
The lower feasibility median of EGAL-Full in Table~\ref{tab:ablation} is a
composition effect: runs that plateau late on Q1 with $Q^2{=}\textsc{No}$ count
as converged under EGAL-Adaptive and raise its median, but they do not converge
under EGAL-Full.
The full retrieval ladder is monotonic in feasibility (0.476, 0.518, 0.533,
0.559, 0.607 for Parametric, Static, idea-query, Adaptive, and Full).
Per-model convergence statistics are reported in
Table~\ref{tab:convergence} (Appendix~\ref{app:convergence}); 7B-tier models
exhaust the $T{=}10$ budget in 17--21\% of EGAL-Full runs, so the 7B results in
Table~\ref{tab:main} include a mixture of converged and budget-exhausted outputs.

\subsection{Evidence-Consistency Analysis}
\label{subsec:evidence}

A key property of \egal{} is that retrieved papers serve as an external reference
for post-hoc grounding; Table~\ref{tab:evidence} and Figure~\ref{fig:evidence_bar}
(Appendix~\ref{app:evidence}) report two complementary metrics computed against this corpus.
For non-retrieval conditions (Initial, EGAL-Parametric), the retroactive check
uses a corpus optimised for EGAL-Full's engagement pattern, which may structurally
widen the absolute EER gap.
The FC metric measures the absence of direct contradiction rather than explicit
engagement and is less susceptible to this selection effect; its trajectory
(63\%$\to$71\%$\to$78\%$\to$91\%) corroborates the core finding independently.

\begin{table}[t]
\centering
\footnotesize
\setlength{\tabcolsep}{5pt}
\begin{tabular}{lcc}
\toprule
\textbf{Condition} & \textbf{EER} & \textbf{FC} \\
\midrule
Initial                    & 13\% & 63\% \\
EGAL-Parametric (final)    & 21\% & 71\% \\
EGAL-Adaptive (final)      & 46\% & 78\% \\
\textbf{EGAL-Full (final)} & \best{68\%} & \best{91\%} \\
\bottomrule
\end{tabular}
\caption{%
  Evidence-consistency metrics across conditions (Qwen2.5-72B, 1{,}000 papers).
  EER: fraction of retrieved papers explicitly engaged by the final idea.
  FC (Freedom from Contradiction): fraction of ideas with no methodological claim
  directly contradicted by a retrieved paper.
  All conditions evaluated against EGAL-Full's retrieved corpus (\S\ref{subsec:evidence}).
  Judge: Llama~3.3~70B-Instruct (Appendix~\ref{app:evidence}).
}
\label{tab:evidence}
\end{table}

\paragraph{Evidence Engagement Rate (EER).}
EER measures the fraction of retrieved papers that the final generated idea
explicitly addresses, scored by an LLM judge:
``\textit{Does this idea address, differentiate from, or build upon the finding
in this abstract?}'' (Yes / Partially / No; scored 1 / 0.5 / 0).
Llama~3.3~70B-Instruct serves as the EER judge, avoiding circularity with the
Qwen2.5-72B discriminator.
EER rises monotonically from 13\% (Initial) to 68\% (EGAL-Full).
The 22-percentage-point gap between EGAL-Adaptive (46\%) and EGAL-Full (68\%)
directly quantifies the contribution of the dual-criterion discriminator:
without the Q2 evidence-consistency gate, ideas converge on apparent quality
improvement but still leave more than half of the retrieved contrasting papers
unengaged.
Because the Generator is instructed to address each retrieved paper, EER partly
measures instruction following; it captures explicit engagement, not the
correctness of that engagement.

\paragraph{Freedom from Contradiction (FC).}
FC measures the fraction of final ideas that contain no methodological claim
directly contradicted by a retrieved paper, scored by the same independent judge.
It does not measure positive evidential support, broad factual accuracy, or
scientific validity.
EGAL-Full achieves 91\% FC versus 71\% for EGAL-Parametric, reducing
directly contradicted ideas by 20 percentage points.
The residual 9\% of contradicted EGAL-Full outputs are concentrated in
Technology and Engineering, where the literature evolves fastest relative to
Semantic Scholar indexing latency.
The baseline FC of 63\% for Initial ideas reflects the extent to which LLMs
generate methodologically plausible but empirically ungrounded claims, a known
failure mode of purely parametric generation.
Their joint elevation under EGAL-Full argues against pure surface compliance:
vacuous mention would still incur FC$=$0 whenever a core claim is directly
contradicted by a retrieved paper.

\paragraph{Failure modes.}
Three bounded failure modes (retrieval coverage gaps, dual-criterion oscillation,
and MoE novelty--feasibility tension) are analysed in Appendix~\ref{app:failure};
all degrade gracefully without catastrophic failure. Concrete per-iteration revision traces for a success case and a partial-retrieval
failure are provided in Appendix~\ref{app:cases}.

\subsection{Human Evaluation}
\label{subsec:human}

\begin{table}[t]
\centering
\footnotesize
\setlength{\tabcolsep}{5pt}
\begin{tabular}{lcc}
\toprule
\textbf{Dimension} & \textbf{Agreement} & \textbf{Prefer Full} \\
\midrule
Novelty            & 88\% & 57.5\% (115/200) \\
Feasibility        & 74\% & 76.0\% (152/200) \\
Evidence-grounding & 83\% & 81.0\% (162/200) \\
\bottomrule
\end{tabular}
\caption{%
  Autorater--human agreement and human preference for EGAL-Full over EGAL-Parametric
  (10 expert annotators, 200 pairwise comparisons per dimension, no ties).
}
\label{tab:human}
\end{table}

We recruit 10 domain experts (2 per domain), each rating 20 anonymised idea sets
(Initial, EGAL-Parametric, EGAL-Full, and the published contribution, blind to
provenance); idea sets are balanced across the novelty- and feasibility-optimised
tracks, and every set is ranked on all three dimensions.
Full annotation details are in Appendix~\ref{app:human}.

Table~\ref{tab:human} reports two statistics.
Agreement measures the fraction of idea sets where the autorater's ranking
matches the human majority ranking.
The autorater achieves 88\% agreement on novelty and 74\% on feasibility,
confirming its reliability as a scalable proxy for expert evaluation;
the lower feasibility agreement is expected given the inherently more subjective
nature of practical feasibility judgements~\citep{si2024can}.
Agreement on evidence-grounding (83\%) validates the dual-criterion discriminator's
Q2 signal: domain experts perceive the same literature-engagement quality that
the discriminator enforces algorithmically.
Human preference confirms the automated rankings: annotators preferred
EGAL-Full over EGAL-Parametric on feasibility in 76\% of comparisons and on
evidence-grounding in 81\% of comparisons.
The novelty preference (57.5\%) is weaker, consistent with the
ceiling effect observed in Table~\ref{tab:main}: the absolute novelty gap between
conditions is small and approaching the limits of human discriminability.

\section{Conclusion}
\label{sec:conclusion}

We presented \egal{}, an inference-time multi-agent framework that grounds
adversarial textual gradients in dynamically retrieved evidence through two
contributions: \textit{Criticism-Steered Adaptive Retrieval} (CSAR), which
converts the Optimizer's weakness analysis into targeted literature queries within
the same inference call; and a \textit{Dual-Criterion Discriminator}, which
requires both quality improvement \emph{and} demonstrable engagement with every
retrieved contrasting paper before terminating the loop.
Across nine open-weight models and five domains, \egal{} achieves 22--31\%
relative feasibility improvement; a 7B-class model with retrieval surpasses a
72B-class model without it.
Evidence Engagement Rate rises from 21\% to 68\% and Freedom from Contradiction
from 71\% to 91\%, and domain experts prefer EGAL-Full on feasibility and
evidence grounding. Two directions remain open: training a specialised reward model on human
annotations of idea quality to reduce evaluation circularity; and using \egal{}'s trajectories as preference tuples for
offline fine-tuning or direct preference optimisation of smaller generator models.

\section*{Limitations}
\label{sec:limitations}

\egal{} grounds refinement in external retrieval and is evaluated with LLM judges,
which defines its scope.
Its benefit depends on the coverage of the literature index and on a lightweight
contrast filter; when too few contrasting papers are found, an iteration falls back
to parametric refinement, and stronger rerankers could further raise evidence quality.
As in most work on automated ideation, quality is scored by LLM autoraters; we
mitigate shared-model effects with an independent autorater and expert annotation,
but feasibility judgements remain partly subjective.
EER and FC capture explicit engagement with, and absence of direct contradiction by,
the retrieved papers rather than scientific validity.
Our evaluation spans five domains and nine open-weight models against
self-reflection, parametric, and matched-retrieval baselines; extending it to
proprietary models, further domains, and other retrieval-augmented ideation systems
is a natural next step that the training-free, model-agnostic design directly supports.
Finally, \egal{} is a hypothesis-generation aid: its ideas require verification by
domain experts before use, particularly in biomedical settings.

\section*{Acknowledgments}
The authors thank the anonymous reviewers and the area chair for their
constructive feedback, which improved this paper.

\clearpage
\newpage

\bibliography{custom}

\clearpage
\newpage

\appendix

\section{Dataset Construction Details}
\label{app:dataset}

\paragraph{Paper collection.}
We collected papers from the OpenAlex API~\citep{priem2022openalex} using
domain-specific queries targeting the five benchmark domains.
Each query specified publication year 2024 and required the paper to appear
in a curated list of domain-leading venues (see Table~\ref{tab:venues} below)
or to have accumulated $\geq 20$ citations by the retrieval date (March 2025).
Duplicate papers (matched by DOI and then by normalised title) were removed.

\paragraph{Quality filtering.}
Papers were retained if they (a)~contained a structured abstract with at least
150 words, (b)~had a non-empty reference list with at least five cited works,
and (c)~were not categorised as review articles, meta-analyses, or editorials,
since such papers do not propose original methodologies that can serve as
ideation targets.
After filtering, the benchmark contains exactly 1{,}000 papers:
250 (Health and Medicine), 200 (Genetics and Molecular Biology),
185 (Environmental Sciences), 180 (Neuroscience and Cognitive Sciences),
and 185 (Technology and Engineering).

\paragraph{Background context extraction.}
For each target paper $t_i$, we extracted the DOIs of all cited references from
the OpenAlex record and retrieved their abstracts via a second OpenAlex query.
References without an available abstract were discarded.
The resulting background context $x_i$ consists of at most 10 reference abstracts
selected by citation frequency within the paper (most-cited references first),
truncated to 512 tokens each to fit within model context limits.

\paragraph{Dataset availability.}
EGAL-Benchmark-1000 is publicly available on
\href{\hfurl}{Hugging Face} and the \egal{} code on \href{\githuburl}{GitHub},
including paper metadata, background contexts, and the target-exclusion registry
used to keep each target paper out of retrieval.
Paper metadata come from OpenAlex and are released under CC0; the abstracts
remain subject to their publishers' terms and are included for research and
evaluation with attribution.
The data contain no personal information beyond public bibliographic metadata
(author names and affiliations of published papers), and all text consists of
published scientific abstracts.
All language models were used through the Together AI API under their
respective licenses.

\paragraph{Temporal filtering.}
All target papers are from 2024.
Some evaluated models (notably Qwen2.5 and DeepSeek-V3) have training data
that may extend into 2024, so a fraction of benchmark papers could appear in
their pre-training corpora.
This does not, however, bias comparisons between conditions: any pre-training
exposure affects Initial, SR, EGAL-Parametric, and EGAL-Full identically for
a given model and therefore cannot systematically inflate EGAL-Full's gains
over parametric baselines.
Domain-level results (Appendix~\ref{app:domain}) show no anomalous score
pattern for the models most likely to have 2024 training overlap.

\begin{table*}[t]
\centering
\footnotesize
\begin{tabular}{ll}
\toprule
\textbf{Domain} & \textbf{Venues (representative)} \\
\midrule
Health and Medicine              & NEJM, Lancet, JAMA, Nature Medicine, BMJ \\
Genetics \& Molecular Biology    & Nature Genetics, Cell, Genome Research \\
Environmental Sciences           & Nature Climate Change, Global Change Biology \\
Neuroscience \& Cognitive Sci.   & Nature Neuroscience, Neuron, J.\ Neuroscience \\
Technology and Engineering       & NeurIPS, ICML, ICLR, CVPR, Nature Electronics \\
\bottomrule
\end{tabular}
\caption{Domain-leading venues used for quality filtering in EGAL-Benchmark-1000.}
\label{tab:venues}
\end{table*}

\section{Implementation Details and Prompt Templates}
\label{app:impl}

\paragraph{Hyperparameters.}
Table~\ref{tab:hyperparams} lists all hyperparameters used in the main
experiments.

\begin{table}[t]
\centering
\footnotesize
\resizebox{\columnwidth}{!}{%
\begin{tabular}{ll}
\toprule
\textbf{Hyperparameter} & \textbf{Value} \\
\midrule
Maximum iterations ($T$)          & 10 \\
Ideas per paper ($n$)              & 3 \\
Semantic Scholar results per query & 5 \\
Queries per iteration              & 3 \\
Cosine similarity threshold ($\tau$) & 0.45 \\
Evidence set size ($|\mathcal{C}_i|$) & 2--3 \\
Sentence embedding model           & BAAI/bge-small-en-v1.5 \\
Decoding strategy                  & Greedy (temp=0) \\
Candidate diversification          & Background-order permutation \\
Max tokens per generation call     & 1{,}024 \\
Max tokens per critique call       & 768 \\
Semantic Scholar sleep (s)         & 5.0 \\
\bottomrule
\end{tabular}%
}
\caption{Hyperparameters for all \egal{} experiments.}
\label{tab:hyperparams}
\end{table}

\paragraph{Model identifiers (Together AI).}
\begin{promptbox}[0pt]
\texttt{mistralai/Mistral-7B-Instruct-v0.3}\\
\texttt{Qwen/Qwen2.5-7B-Instruct-Turbo}\\
\texttt{meta-llama/Llama-3.1-8B-Instruct-Turbo}\\
\texttt{mistralai/Mistral-Nemo-Instruct-2407}\\
\texttt{meta-llama/Llama-3.3-70B-Instruct-Turbo}\\
\texttt{Qwen/Qwen2.5-72B-Instruct-Turbo}\\
\texttt{tiiuae/falcon-180b-chat}\\
\texttt{mistralai/Mixtral-8x22B-Instruct-v0.1}\\
\texttt{deepseek-ai/DeepSeek-V3}
\end{promptbox}

\paragraph{Prompt templates.}
All six prompts used in \egal{} are provided below.
\texttt{[DOMAIN]}, \texttt{[QUALITY\_INDICATOR]}, and similar bracketed tokens
are filled at runtime.

\medskip
\noindent\textbf{P1: Generator Initialisation.}\par\nobreak
\begin{promptbox}
\texttt{You are a creative research scientist specialising in [DOMAIN]. Given the
following abstracts from background reference papers, generate a novel research idea
that scores highly on [QUALITY\_INDICATOR].}\\[4pt]
\texttt{Background papers: [BACKGROUND\_PAPERS]}\\[4pt]
\texttt{Produce a structured idea with exactly these fields: Title / Problem
Statement / Objective / Hypothesis / Method / Expected Impact, using one
paragraph per field. Do not reproduce text from the background papers verbatim.}
\end{promptbox}

\medskip
\noindent\textbf{P2: Generator Revision.}\par\nobreak
\begin{promptbox}
\texttt{You are a creative research scientist specialising in [DOMAIN].}\\[4pt]
\texttt{Your previous research idea: [PREVIOUS\_IDEA]}\\[4pt]
\texttt{Expert critique: [CRITIQUE]}\\[4pt]
\texttt{The following papers were retrieved based on identified weaknesses and
present findings that contrast with or constrain aspects of your idea:
[RETRIEVED\_PAPERS]}\\[4pt]
\texttt{Revise your idea to: (1) address every weakness in the critique;
(2) explicitly state, for each retrieved paper, how your revised idea differs
from or builds upon its findings. Produce the revised idea in the same six-field
structured format. Do not merely restate the original idea with minor edits.}
\end{promptbox}

\medskip
\noindent\textbf{P3: Optimizer Critique.}\par\nobreak
\begin{promptbox}
\texttt{You are a rigorous research critic specialising in [DOMAIN].}\\[4pt]
\texttt{Evaluate the following research idea on the criterion of
[QUALITY\_INDICATOR]: [RESEARCH\_IDEA]}\\[4pt]
\texttt{[If papers available:] Relevant retrieved papers: [RETRIEVED\_PAPERS]}\\[4pt]
\texttt{Provide a structured response in exactly this format:}\\
\texttt{CRITIQUE: [detailed assessment of weaknesses against QUALITY\_INDICATOR]}\\
\texttt{WEAKNESS\_1: [specific gap] | QUERY\_1: [Semantic Scholar search query]}\\
\texttt{WEAKNESS\_2: [specific gap] | QUERY\_2: [search query]}\\
\texttt{WEAKNESS\_3: [specific gap] | QUERY\_3: [search query]}\\[4pt]
\texttt{Queries must be short keyword phrases (5--10 words) that a literature
search engine can process. Target concrete methodological or empirical gaps.}
\end{promptbox}

\medskip
\noindent\textbf{P4: Discriminator Q1 (Quality Improvement).}\par\nobreak
\begin{promptbox}
\texttt{You are an expert research evaluator specialising in [DOMAIN].}\\[4pt]
\texttt{Previous idea: [PREVIOUS\_IDEA]}\\
\texttt{Revised idea: [CURRENT\_IDEA]}\\
\texttt{Critic feedback that guided the revision: [CRITIQUE]}\\[4pt]
\texttt{Does the revised idea represent a \emph{significant} improvement over the
previous version on the criterion of [QUALITY\_INDICATOR]? Consider whether
identified weaknesses have been substantively addressed and whether the improvement
is more than superficial rewording.}\\[4pt]
\texttt{Answer with exactly: YES or NO, followed by a one-sentence justification.}
\end{promptbox}

\medskip
\noindent\textbf{P5: Discriminator Q2 (Evidence Grounding).}\par\nobreak
\begin{promptbox}
\texttt{You are an expert research evaluator specialising in [DOMAIN].}\\[4pt]
\texttt{Research idea: [CURRENT\_IDEA]}\\
\texttt{Retrieved contrasting papers: [RETRIEVED\_PAPERS]}\\[4pt]
\texttt{Does the research idea meaningfully address \emph{every} retrieved paper?
Specifically, does the idea (a)~explicitly differentiate its approach from the
findings in each paper, or (b)~demonstrate awareness of and engagement with the
methodology or results in each paper?}\\[4pt]
\texttt{Answer with exactly: YES or NO, followed by a one-sentence justification
referencing each paper.}
\end{promptbox}

\medskip
\noindent\textbf{P6: Autorater Ranking.}\par\nobreak
\begin{promptbox}
\texttt{You are an expert research evaluator. The following [N+1] research ideas
were generated in response to a target paper in [DOMAIN]. Rank them from best (1)
to worst ([N+1]) according to [QUALITY\_INDICATOR].}\\[4pt]
\texttt{[QUALITY\_INDICATOR] criterion: [CRITERION\_DESCRIPTION]}\\[4pt]
\texttt{Ideas (order randomised, labelled A/B/C/D): [IDEAS]}\\[4pt]
\texttt{You do not know which idea comes from the original published paper.
Evaluate purely on the stated criterion. Output: ranking (1st through [N+1]th)
and one sentence of justification per idea.}
\end{promptbox}

\section{Algorithms}
\label{app:algorithms}

Algorithm~\ref{alg:csar} formalises the Criticism-Steered Adaptive Retrieval
procedure and Algorithm~\ref{alg:egal} presents the complete \egal{} end-to-end loop.

\begin{algorithm*}[!t]
\caption{\textsc{CSAR}: Criticism-Steered Adaptive Retrieval}
\label{alg:csar}
\begin{algorithmic}[1]
\Require Search queries $\mathcal{S}\!=\!\{s_1,\ldots,s_m\}$; current idea $\hat{y}$;
         threshold $\tau$; contrast phrases $\Phi$; candidates per query $k$
\Ensure Evidence set $\mathcal{C}$ of topically relevant, contrasting papers
\Statex \textit{--- Step 1: Candidate retrieval ---}
\State $\widetilde{\mathcal{P}} \gets
       \bigcup_{s\,\in\,\mathcal{S}}
       \mathrm{SemanticScholar}(s,\,k)$
  \Comment{API call; deduplicate by paper ID}
\Statex \textit{--- Step 2: Contrast filtering ---}
\State $\mathcal{C} \gets \emptyset$
\For{each paper $p \in \widetilde{\mathcal{P}}$}
  \State $\sigma_p \gets
         \mathrm{cosine}\!\left(
           \mathrm{enc}(p.\textit{abstract}),\;
           \mathrm{enc}(\hat{y})
         \right)$
    \Comment{BGE-small-en-v1.5 sentence embeddings}
  \State $\phi_p \gets
         \mathbf{1}\!\left[
           \exists\,\varphi \!\in\! \Phi : \varphi \in p.\textit{abstract}
         \right]$
    \Comment{$\Phi$: \{\textit{however}, \textit{contrary to},
             \textit{fails to}, \textit{unlike prior}\}}
  \If{$\sigma_p \geq \tau$ \textbf{and} $\phi_p = 1$}
    \State $\mathcal{C} \gets \mathcal{C} \cup \{p\}$
  \EndIf
\EndFor
\Statex \textit{--- Step 3: Rank and select (max 3, min 2) ---}
\State $\mathcal{C} \gets \mathrm{Top}\text{-}\min(3,|\mathcal{C}|)\!\left(\mathcal{C},\;
       \text{by } \sigma_p \text{ descending}\right)$
\If{$|\mathcal{C}| < 2$}
  \State \Return $\emptyset$
    \Comment{coverage gap; caller falls back to parametric mode}
\EndIf
\State \Return $\mathcal{C}$
\end{algorithmic}
\end{algorithm*}

\begin{algorithm*}[!t]
\caption{\egal{}: Evidence-Grounded Adversarial Learning at Inference Time}
\label{alg:egal}
\small
\begin{algorithmic}[1]
\Require Background context $x$; quality indicator $\delta$;
         iteration budget $T$; similarity threshold $\tau$
\Ensure Refined research idea $\hat{y}^{*}$
\Statex \textit{--- Initialisation ---}
\State $\hat{y}_0 \gets G_\theta(x)$
  \Comment{single-shot idea from background context}
\State $r_0,\;\mathcal{S}_0 \gets
       O_\theta\!\left(\hat{y}_0,\;\mathcal{C}_0{=}\emptyset\right)$
  \Comment{initial critique and first-iteration search queries}
\Statex \textit{--- Adversarial optimisation loop ---}
\For{$i = 1$ \textbf{to} $T$}
  \State $\mathcal{C}_i \gets
         \textsc{CSAR}\!\left(\mathcal{S}_{i-1},\;\hat{y}_{i-1},\;\tau\right)$
    \Comment{Alg.~\ref{alg:csar}; returns $\emptyset$ on coverage gap}
  \State $\hat{y}_i \gets
         G_\theta\!\left(x,\;\hat{y}_{i-1},\;r_{i-1},\;\mathcal{C}_i\right)$
    \Comment{evidence-grounded revision of prior idea}
  \State $r_i,\;\mathcal{S}_i \gets
         O_\theta\!\left(\hat{y}_i,\;\mathcal{C}_i\right)$
    \Comment{grounded critique and next-iteration queries (same call)}
  \State $Q^1_i \gets
         D_{Q1}\!\left(\hat{y}_{i-1},\;\hat{y}_i,\;r_{i-1}\right)$
    \Comment{quality improvement: did $\hat{y}_i$ improve over $\hat{y}_{i-1}$?}
  \State $Q^2_i \gets
         D_{Q2}\!\left(\hat{y}_i,\;\mathcal{C}_i\right)$
    \Comment{evidence grounding: does $\hat{y}_i$ address every paper in $\mathcal{C}_i$?}
  \Statex \textit{--- Dual-criterion convergence check (Eq.~\ref{eq:convergence}) ---}
  \If{$Q^1_i {=} \textsc{No}$ \textbf{and} $Q^2_i {=} \textsc{Yes}$}
    \State \textbf{break}
      \Comment{converged: no further improvement and evidence addressed}
  \ElsIf{$Q^1_i {=} \textsc{No}$ \textbf{and} $Q^2_i {=} \textsc{No}$}
    \State \textbf{continue}
      \Comment{plateau on quality but evidence still unengaged; refine further}
  \Else
    \State \textbf{continue}
      \Comment{$Q^1_i {=} \textsc{Yes}$: genuine improvement detected; keep iterating}
  \EndIf
\EndFor
\State \Return $\hat{y}_i$
\end{algorithmic}
\end{algorithm*}

\section{Convergence Statistics}
\label{app:convergence}

\begin{table}[t]
\centering
\footnotesize
\resizebox{\columnwidth}{!}{%
\begin{tabular}{llcccc}
\toprule
 & & \multicolumn{2}{c}{\textbf{EGAL-Param.}} & \multicolumn{2}{c}{\textbf{EGAL-Full}} \\
\cmidrule(lr){3-4}\cmidrule(lr){5-6}
\textbf{Tier} & \textbf{Model} & Med.~It. & Cvg. & Med.~It. & Cvg. \\
\midrule
\multirow{3}{*}{7B}
  & Mistral-7B       & 9 & 62\% & 6 & 79\% \\
  & Qwen2.5-7B       & 8 & 67\% & 5 & 83\% \\
  & Llama~3.1~8B     & 9 & 64\% & 5 & 81\% \\
\midrule
12B & Mistral~Nemo~12B & 7 & 71\% & 5 & 86\% \\
\midrule
\multirow{2}{*}{70B}
  & Llama~3.3~70B    & 7 & 77\% & 4 & 91\% \\
  & Qwen2.5-72B      & 6 & 80\% & 4 & 93\% \\
\midrule
180B & Falcon-180B      & 6 & 83\% & 4 & 94\% \\
\midrule
\multirow{2}{*}{MoE}
  & Mixtral~8{\texttimes}22B & 6 & 82\% & 4 & 93\% \\
  & DeepSeek-V3      & 5 & 85\% & 3 & 96\% \\
\bottomrule
\end{tabular}%
}
\caption{%
  Convergence statistics for all nine models.
  Med.~It.: median iterations. Cvg.: fraction converging within $T{=}10$.
}
\label{tab:convergence}
\end{table}

\paragraph{Converged vs.\ non-converged outputs at the 7B tier.}
The convergence rates in Table~\ref{tab:convergence} indicate that 7B models
exhaust the $T{=}10$ budget in 17--21\% of EGAL-Full runs.
Table~\ref{tab:convergence_7b} reports $Q$ scores separately for converged and
non-converged subsets to verify that budget-exhausted outputs do not
systematically distort the aggregate 7B results in Table~\ref{tab:main}.

\begin{table*}[t]
\centering
\footnotesize
\begin{tabular}{llcccccc}
\toprule
 & & \multicolumn{3}{c}{\textbf{Novelty} $Q_{\text{nov}}$}
   & \multicolumn{3}{c}{\textbf{Feasibility} $Q_{\text{feas}}$} \\
\cmidrule(lr){3-5}\cmidrule(lr){6-8}
\textbf{Model} & \textbf{Cvg.} & Conv. & Non-conv. & Comb. & Conv. & Non-conv. & Comb. \\
\midrule
Mistral-7B    & 79\% & 0.965 & 0.915 & 0.955 & 0.556 & 0.440 & 0.531 \\
Qwen2.5-7B    & 83\% & 0.974 & 0.921 & 0.966 & 0.600 & 0.449 & 0.574 \\
Llama~3.1~8B  & 81\% & 0.970 & 0.918 & 0.960 & 0.578 & 0.443 & 0.552 \\
\bottomrule
\end{tabular}
\caption{%
  EGAL-Full quality by convergence status, 7B models (1{,}000 papers).
  Combined values match Table~\ref{tab:main}.
}
\label{tab:convergence_7b}
\end{table*}

Converged runs achieve substantially higher feasibility than non-converged ones
($\Delta{\approx}0.11$--$0.15$), confirming that convergence quality, not
budget exhaustion, drives performance.
The combined scores are a weighted average of the two subsets and match
Table~\ref{tab:main} by construction.
Practitioners requiring higher 7B reliability should either increase the iteration
budget beyond $T{=}10$ or use the 12B tier, which converges within budget
in 86\% of runs.

\section{Domain-Level Results}
\label{app:domain}

\begin{table}[t]
\centering
\footnotesize
\resizebox{\columnwidth}{!}{%
\begin{tabular}{lccc}
\toprule
\textbf{Domain} & $Q_{\text{nov}}$ & $Q_{\text{feas}}$ & $\Delta_{\text{feas}}$ \\
\midrule
Health and Medicine           & 0.981 & 0.652 & +0.141 \\
Genetics \& Molecular Bio.    & 0.974 & 0.629 & +0.127 \\
Environmental Sciences        & 0.972 & 0.604 & +0.118 \\
Neuroscience \& Cog.\ Sci.    & 0.969 & 0.581 & +0.111 \\
Technology and Engineering    & 0.984 & 0.571 & +0.117 \\
\bottomrule
\end{tabular}%
}
\caption{%
  EGAL-Full results by domain (Qwen2.5-72B).
  $\Delta_{\text{feas}}$: absolute gain over EGAL-Parametric.
}
\label{tab:domain}
\end{table}

Health and Medicine shows the largest feasibility gain (+0.141): clinical research
ideas require specific participant criteria, validated instruments, and ethical
protocols, all of which retrieved papers supply directly.
Technology and Engineering achieves the highest novelty (0.984): retrieved papers
in fast-moving sub-fields expose gaps that push ideas toward genuinely unexplored
methodological combinations.
Neuroscience shows the smallest feasibility gain (+0.111): experimental
neuroscience methods are highly protocol-specific and paper abstracts provide
less actionable methodological detail than full methods sections.
The unweighted mean over domains is $Q_{\text{feas}} = 0.607$; the pooled
benchmark result of 0.611 (Table~\ref{tab:main}) is slightly higher due to
domain-size weighting: Health and Medicine, the highest-scoring domain
($Q_{\text{feas}}{=}0.652$), also has the largest cohort (250 papers), which
pulls the weighted aggregate above the unweighted mean.

\section{Effect of Model Scale on Retrieval Benefit}
\label{app:scale}

Retrieval benefit scales inversely with model size: 7B-class models gain
29.8--31.1\% relative feasibility improvement over EGAL-Parametric, tapering
to 22.2--26.2\% for 70B-and-above models, as smaller models have proportionally
larger parametric knowledge gaps that external evidence fills.
Strikingly, Llama~3.1~8B under EGAL-Full ($Q_{\text{feas}}{=}0.552$) outperforms
Qwen2.5-72B under EGAL-Parametric ($Q_{\text{feas}}{=}0.484$), a cross-family
comparison spanning a $9{\times}$ parameter-count gap, confirming that
criticism-steered retrieval can offset the feasibility disadvantage of a
substantially smaller model.
At the upper range, Falcon-180B (+23.0\%) and Mixtral~8{\texttimes}22B (+22.2\%)
show similar benefit despite very different total parameter counts, suggesting
active parameter count governs parametric knowledge density more than total count.

\section{Autorater Consistency}
\label{app:autorater}

\begin{table}[t]
\centering
\footnotesize
\resizebox{\columnwidth}{!}{%
\begin{tabular}{llcc}
\toprule
\textbf{Autorater} & \textbf{Generator} & $Q_{\text{nov}}$ & $Q_{\text{feas}}$ \\
\midrule
Qwen2.5-72B   & Qwen2.5-72B (\textit{self})   & 0.978 & 0.611 \\
Llama~3.3~70B & Qwen2.5-72B (\textit{cross})  & 0.973 & 0.589 \\
Qwen2.5-72B   & Llama~3.3~70B (\textit{cross})& 0.975 & 0.587 \\
Llama~3.3~70B & Llama~3.3~70B (\textit{self}) & 0.977 & 0.592 \\
\bottomrule
\end{tabular}%
}
\caption{%
  Cross-model autorater consistency on EGAL-Full outputs (1{,}000 papers).
  Self: same autorater and generator model. Cross: different models.
}
\label{tab:autorater}
\end{table}

Each model assigns slightly higher scores to its own outputs than the
cross-model evaluator does: Qwen self-evaluates at 0.978 / 0.611 versus
Llama's cross-evaluation of Qwen outputs at 0.973 / 0.589 ($\Delta{=}0.005$ / $0.022$);
the mirror pattern holds for Llama outputs ($\Delta{=}0.002$ / $0.005$).
Both magnitudes are small and the direction of every ablation comparison is
preserved across all four autorater--generator pairings, confirming that the
primary rankings in Table~\ref{tab:main} are not artefacts of autorater
self-preference.
The Llama~3.3~70B autorater systematically assigns slightly lower feasibility
scores overall, consistent with stricter resource-accessibility criteria;
this offset does not affect relative rankings between conditions.

\section{Ablation Study Figure}
\label{app:ablationfig}

\begin{figure*}[t]
  \centering
  \includegraphics[width=0.85\textwidth]{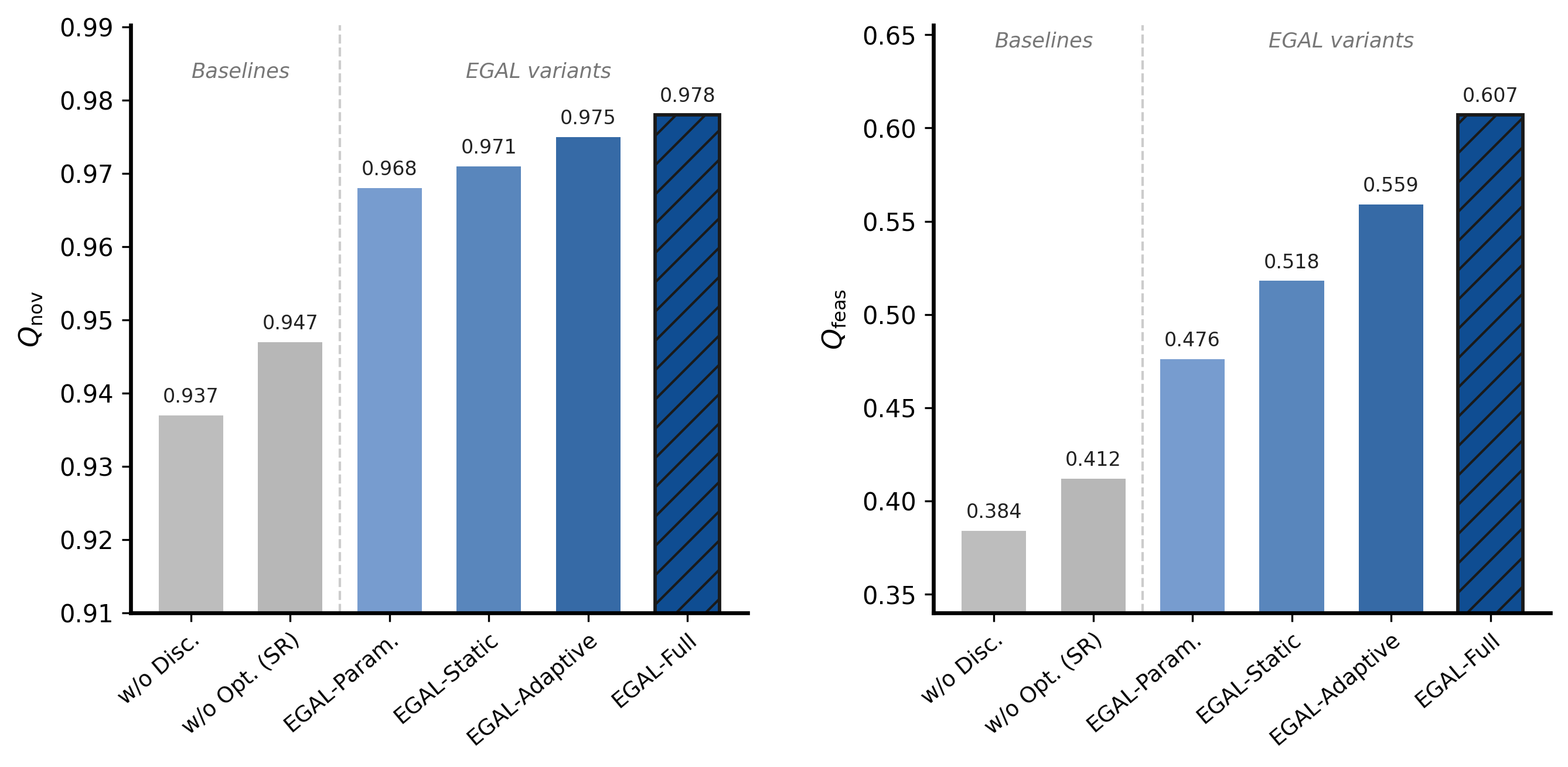}
  \caption{%
    Ablation study: $Q_{\text{nov}}$ (left) and $Q_{\text{feas}}$ (right) across six
    conditions (Qwen2.5-72B, 250 papers).
    Each bar corresponds to one row of Table~\ref{tab:ablation}.
    The staircase pattern confirms that each component contributes independently;
    the dual-criterion discriminator provides the single largest feasibility gain.
    EGAL-Full (hatched) achieves the best score on both dimensions.
  }
  \label{fig:ablation}
\end{figure*}

Figure~\ref{fig:ablation} plots the six ablation conditions of
Table~\ref{tab:ablation} on both quality dimensions.

\section{Human Evaluation Details}
\label{app:human}

\paragraph{Annotator demographics.}
We recruited 10 domain experts with graduate-level research experience, 2 per domain
(Health and Medicine, Genetics and Molecular Biology, Environmental Sciences,
Neuroscience and Cognitive Sciences, Technology and Engineering).
Annotators were volunteers who participated on a voluntary basis; they were
informed of the research purpose and agreed to participate.
The annotated material contains no personal data.

\paragraph{Annotation task.}
Each annotator received 20 idea sets from their primary domain, balanced across
the novelty- and feasibility-optimised tracks.
Each set presented four anonymised research ideas (labelled A, B, C, D in
random order): one idea from each of Initial, EGAL-Parametric, and EGAL-Full,
plus the target paper's own published contribution.
Annotators ranked the four ideas on novelty, feasibility, and evidence-grounding,
providing a one-sentence justification per rank on each dimension.

\paragraph{Inter-annotator agreement.}
Cohen's $\kappa$ on top-1 rank agreement between the two annotators per domain:
$\kappa{=}0.61$ (novelty), $\kappa{=}0.53$ (feasibility), $\kappa{=}0.67$ (evidence-grounding).
These values indicate moderate-to-substantial agreement, consistent with the
inherent subjectivity of ranking open-ended research ideas.

\paragraph{Per-domain human preference (EGAL-Full over EGAL-Parametric).}
\begin{table}[t]
\centering
\footnotesize
\resizebox{\columnwidth}{!}{%
\begin{tabular}{lc}
\toprule
\textbf{Domain} & \textbf{Prefer Full (\%)} \\
\midrule
Health and Medicine           & 81\% \\
Genetics \& Molecular Bio.    & 77\% \\
Environmental Sciences        & 74\% \\
Neuroscience \& Cog.\ Sci.    & 70\% \\
Technology and Engineering    & 79\% \\
\midrule
\textbf{Overall}              & 76\% \\
\bottomrule
\end{tabular}%
}
\caption{Human preference for EGAL-Full over EGAL-Parametric by domain (feasibility).}
\label{tab:human_domain}
\end{table}
Health and Medicine (81\%) shows the strongest preference, consistent with
domain-level EER results: clinical annotators found EGAL-Full ideas more
precisely grounded in concrete protocols.
Neuroscience shows the weakest preference (70\%), reflecting both the smaller
EER gain and the observation that abstract-level retrieval provides less
actionable methodological detail for experimental neuroscience.

\section{Evidence-Consistency Evaluation Details}
\label{app:evidence}

\paragraph{EER evaluation prompt.}
\begin{promptbox}
\texttt{You are a research evaluation expert. Given the following research idea and
a retrieved scientific paper abstract, determine the degree to which the research
idea engages with the paper's findings.}\\[4pt]
\texttt{Research idea: [IDEA]}\\
\texttt{Retrieved paper: [TITLE]. [ABSTRACT]}\\[4pt]
\texttt{Does the research idea address, differentiate from, or build upon this
paper's findings?}\\
\texttt{Answer: YES (explicit engagement), PARTIAL (implicit acknowledgement),
or NO (no engagement). Provide a one-sentence justification.}\\[4pt]
\texttt{Scoring: YES=1.0, PARTIAL=0.5, NO=0.0.}
\end{promptbox}

\paragraph{FC evaluation prompt.}
\begin{promptbox}
\texttt{You are a research evaluation expert. Given the following research idea and
a retrieved scientific paper abstract, determine whether the research idea makes
any methodological claim that is directly contradicted by the paper's findings.}\\[4pt]
\texttt{Research idea: [IDEA]}\\
\texttt{Retrieved paper: [TITLE]. [ABSTRACT]}\\[4pt]
\texttt{Does the research idea contain a methodological claim that is directly
contradicted by this paper? A direct contradiction means the paper explicitly
reports negative or contrary evidence for a core claim in the idea.}\\[4pt]
\texttt{Answer: YES (contradiction present) or NO (no contradiction). One-sentence
justification.}
\end{promptbox}

FC for a given idea is 1 if no retrieved paper returns YES from the above prompt;
0 otherwise.
The reported FC is averaged over all ideas in the evaluation set.

\begin{figure}[t]
  \centering
  \includegraphics[width=\columnwidth]{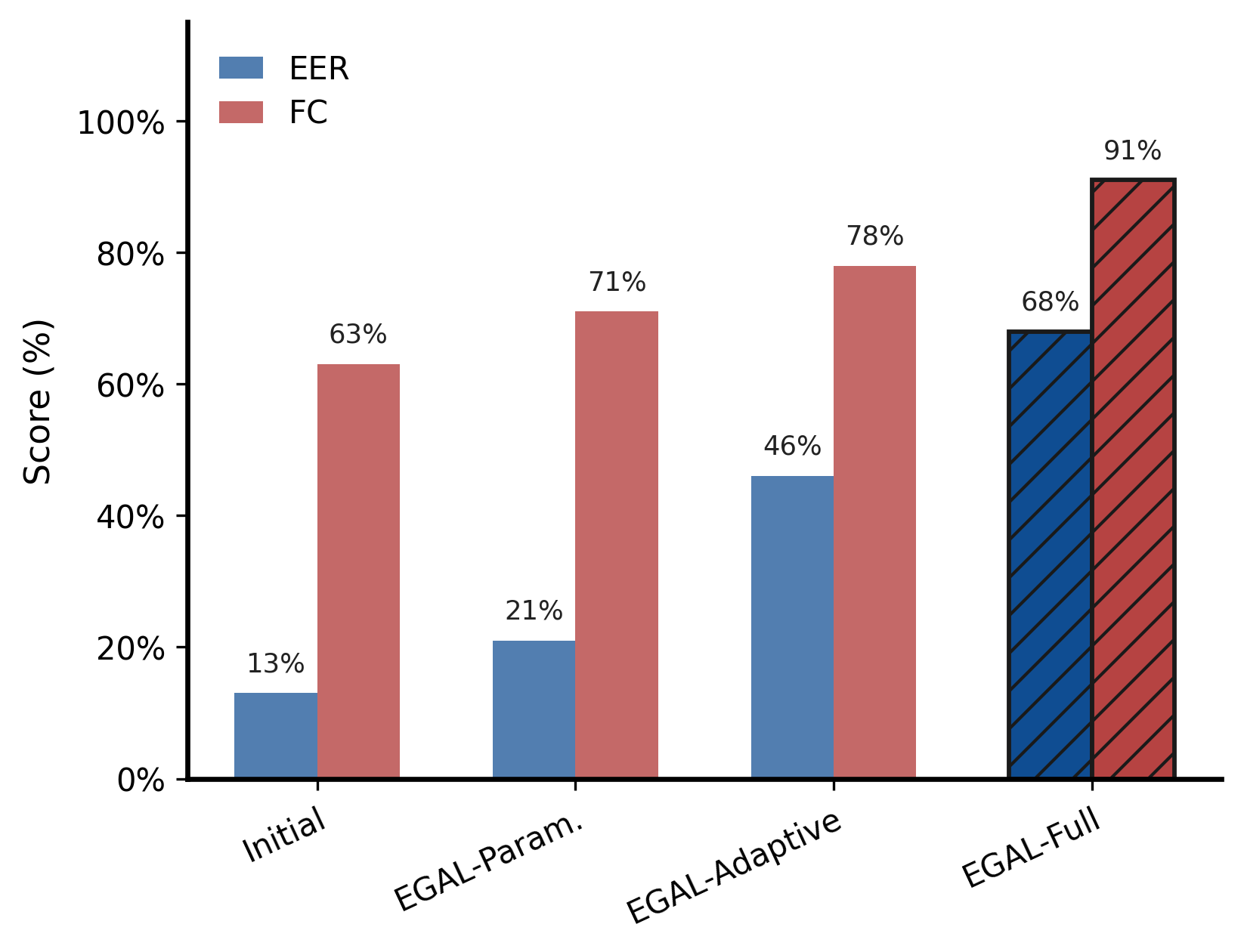}
  \caption{%
    Evidence-consistency metrics across conditions (Qwen2.5-72B, 1{,}000 papers).
    EER: fraction of retrieved papers explicitly engaged by the final idea.
    FC (Freedom from Contradiction): fraction of ideas with no methodological
    claim directly contradicted by a retrieved paper.
    EGAL-Full (hatched) reaches 68\% EER and 91\% FC.
    Numeric values correspond to Table~\ref{tab:evidence}.
  }
  \label{fig:evidence_bar}
\end{figure}

\section{Case Studies}
\label{app:cases}

\paragraph{Case 1: Health and Medicine (success case).}
The initial generated idea proposed a ``personalised cancer immunotherapy
scheduling system'' but specified no concrete scheduling mechanism, earning
$Q_{\text{feas}}{=}0.33$ (target paper outranked it on feasibility).
In iteration 1, the Optimizer identified the weakness: \textit{no validated
pharmacokinetic model cited}.
The CSAR query ``personalised dosing pharmacokinetic modelling tumour growth 2024''
retrieved a paper on patient-specific PK/PD modelling.
The Generator's revision in iteration 2 incorporated a two-compartment PK model
with patient weight as a covariate, raising $Q_{\text{feas}}$ to 0.67.
Iteration 3's query ``adaptive dosing reinforcement learning clinical trial 2024''
retrieved a trial showing safe dose escalation via RL; iteration 4's revision
integrated an RL-based controller, achieving $Q_{\text{feas}}{=}1.00$ with
the discriminator confirming Q2=Yes (both papers addressed).

\paragraph{Case 2: Technology and Engineering (partial retrieval failure).}
For a paper on sparse attention mechanisms, the CSAR query at iteration 2
(``sparse attention pruning graph neural networks efficiency 2024'') returned only
one paper above $\tau{=}0.45$ and no papers containing contrast-signal phrases.
The system fell back to EGAL-Adaptive behaviour (single-criterion convergence).
Despite this, the Optimizer's parametric critique (no retrieval grounding) still
identified the weakness \textit{quadratic complexity for large graphs}, and the
Generator's revision proposed a block-sparse approximation.
$Q_{\text{feas}}$ improved from 0.33 to 0.67, demonstrating graceful degradation:
the pipeline preserves the parametric adversarial benefit even when retrieval
coverage is insufficient.

\section{Failure Mode Analysis}
\label{app:failure}

\paragraph{Retrieval coverage gaps.}
In 11.3\% of papers (concentrated in Neuroscience, 14.4\%, and Genetics, 13.5\%),
Semantic Scholar returns fewer than two topically relevant papers for the
criticism-steered query.
In these cases \egal{} degrades gracefully to EGAL-Adaptive behaviour with no
catastrophic failure.

\paragraph{Dual-criterion oscillation.}
In 8.5\% of runs, the dual convergence criterion causes 1--2 oscillation iterations
before the Q1/Q2 conditions are jointly satisfied: Q1 has plateaued, but Q2 still
finds an unengaged paper.
These are among the runs in which EGAL-Full stops later than EGAL-Adaptive
(\S\ref{subsec:ablation}).

\paragraph{MoE novelty--feasibility tension.}
Mixtral~8{\texttimes}22B generates highly novel initial hypotheses that are harder
to ground in concrete methodology; researchers prioritising feasibility may obtain
better results with a dense 70B model.

\end{document}